\documentclass[10pt,letterpaper]{article}

\usepackage[
    letterpaper,
    top=0.85in,
    left=1.25in,
    right=0.85in,
    footskip=0.75in
]{geometry}

\usepackage[utf8]{inputenc}

\usepackage{cite}

\usepackage{nameref,hyperref}
\usepackage{booktabs}
\usepackage{makecell}
\usepackage[right]{lineno}

\usepackage{microtype}
\DisableLigatures[f]{encoding = *, family = * }

\raggedright
\usepackage{changepage}

\usepackage[aboveskip=1pt,labelfont=bf,labelsep=period,singlelinecheck=off]{caption}

\makeatletter
\renewcommand{\@biblabel}[1]{\quad#1.}
\makeatother

\usepackage{lastpage,fancyhdr,graphicx}
\usepackage{epstopdf}
\usepackage{color}

\definecolor{Gray}{gray}{.25}

\usepackage{graphicx}

\usepackage{sidecap}

\usepackage{wrapfig}
\usepackage[pscoord]{eso-pic}
\usepackage[fulladjust]{marginnote}
\reversemarginpar
\usepackage{ragged2e}
\justifying

\begin{document}
\vspace*{0.35in}

\begin{flushleft}
{\Large
\textbf\newline{MCFI: A Multi-Session Colored Fundus Image Dataset}
}
\newline
\\
Sangeeta Biswas\textsuperscript{1,*},
Md. Iqbal Aziz Khan\textsuperscript{1},
Zakia Zinat Choudhury\textsuperscript{1},
Bimal Kumar Pramanik\textsuperscript{1},
Subrata Pramanik\textsuperscript{1},
Md. Ahanaf Arif Khan\textsuperscript{1},
Sanjoy Kumar Chakravarty\textsuperscript{1},
Md. Firoz Uddin\textsuperscript{2}
\\
\bigskip
\bf{1} Department of Computer Science and Engineering, Faculty of Engineering, University of Rajshahi, Rajshahi, Bangladesh

\bf{2} Department of Ophthalmology, Barind Medical College \& Hospital, Rajshahi, Bangladesh 
\\
\bigskip

\textbf{Email:} \texttt{sangeeta.cse@ru.ac.bd}, \texttt{iqbal\_aziz\_khan@ru.ac.bd}, \texttt{zakiaru01@ru.ac.bd}, \texttt{bkp@ru.ac.bd}, \texttt{sprmnk@ru.ac.bd}, \texttt{s1910676110@ru.ac.bd}, \texttt{sanjoy.cse@ru.ac.bd}, and \texttt{dr.firoz\_bd@yahoo.com}.
\vspace{10pt}

* Corresponding Author: sangeeta.cse@ru.ac.bd

\end{flushleft}

\section*{Abstract}
The Multi-session Colored Fundus Image (MCFI) dataset was developed to support research mainly in retinal biometrics, biomedical image analysis, cross-session image registration, and evaluation of temporal stability and cross-session generalizability. It contains 442 high-resolution (3072 × 3072 pixels) RGB fundus images acquired from 37 unique participants between September 2022 and April 2026 at the Department of Computer Science and Engineering, University of Rajshahi, Bangladesh. This dataset includes images of both the right and left eyes of each participant, captured over 2–7 imaging sessions. It also contains participant-provided demographic and health information, such as details about eye-related symptoms, treatment history, and medical conditions, i.e., diabetes, hypertension, and heart disease. It is publicly available in Mendeley Data: \url{https://doi.org/10.17632/stskv6zjt9.1}.

\section{Introduction}

Colored fundus images play an important role in ophthalmic examination and research for developing computer-aided automatic systems by providing valuable visual information for assessing ocular conditions and retinal manifestations of systemic diseases~\cite{Abramoff2010,Poplin2018,Gulshan2016,Li2021Review}. In addition to their clinical and biomedical applications, fundus images have gained attention in biometric research. The retinal vascular network exhibits complex structural patterns that have demonstrated potential for individual identification and verification as a biometric feature~\cite{Marshall2002,Xu2005,Marino2006,Farzin2008,Arkala2009,Ortega2009b,Agopov2011,Barkhoda2011,Lajevardi2013,Sadikoglu2016,Frucci2017}. Since retinal features are derived from internal anatomical structures, they offer a distinctive approach to physiological biometric recognition. Recent deep learning studies have further demonstrated the potential of fundus images for patient re-identification~\cite{Nebbia2025} and identity verification across different imaging devices and extended follow-up periods. However, near-duplicate images may lead to inflated re-identification performance~\cite{Engelmann2026}. Therefore, evaluating retinal biometric systems across separate imaging sessions, repeated acquisitions, and both eyes of the same individual is essential for assessing their reliability and generalizability. These requirements highlight the need for diverse, well-organized, and accessible fundus image datasets that support the development, evaluation, and validation of reliable computational methods.

\begin{table}[!h]
\caption{\label{tab:dataset} Brief description of some publicly available datasets for fundus image processing-related research. Notation: \#: Number of, Imgs.: Images, Ind.: Individuals, FOV: Field of View, H: Height, W: Width, NA: Information Not Available, Avg.: Average, DR: Diabetic Retinopathy, DME: Diabetic Macular Edema, AMD: Age-related Macular Degeneration, RIQA: fundus image Quality Assessment, CRBV: Central Retinal Blood Vessels, MA: Microaneurysm, A/V: Artery/Vein, seg.: Segmentation, OD: Optic Disc (in this table only; elsewhere OD denotes the right eye).}\vspace{5pt}
\setlength\tabcolsep{1.0pt}
\centering
\resizebox{\textwidth}{!}{
\begin{tabular}{|l|c|c|r|r|r|r|c|c|c|} 
\hline 
\multicolumn{1}{|c|}{\textbf{Dataset}}& \textbf{Year} & \textbf{H} $\mathbf{\times}$ \textbf{W}      & \# \textbf{Imgs.}& \textbf{FOV} & \textbf{\# Ind.} & \textbf{Age}  &\textbf{Sessions}& \multicolumn{1}{|c|}{\textbf{Camera}} & \multicolumn{1}{|c|}{\textbf{Purpose}}\\\hline\hline

\href{https://drive.grand-challenge.org/}{DRIVE}~\cite{DB_DRIVE_Q1}           & 2004 & $584\times565$    & 40       &$45^{\circ}$& 400 & 25-90  &NA  & Canon CR5 3CCD & CRBV segmentation \\\hline

\href{https://www.it.lut.fi/project/imageret/diaretdb1/diaretdb1_v_1_1.zip}{DIARETDB1}~\cite{DB_DIARETDB1_1,DB_DIARETDB1_2}                     & 2007 & $1152\times1500$ & 89 & $50^{\circ}$ & NA & NA  &NA  & NA & DR detection \\\hline

\href{http://www.ia.uned.es/~ejcarmona/DRIONS-DB.html}{DRIONS-DB}~\cite{DB_DRIONS_Q1} & 2008 &$400\times600$ & 110 & $\approx30^{\circ}$ & 55 & \makecell[r]{53\\(Avg.)}  &NA  & NA & \makecell{Optic disc \\ segmentation}\\\hline

\href{http://www.adcis.net/en/third-party/messidor/}{Messidor}~\cite{DB_MESSIDOR_Q3}     & 2008 & \makecell{$960\times1440$\\$1488\times2240$\\$1536\times2304$}   & \makecell[r]{588\\400\\212}      &$45^{\circ}$& NA & NA &NA  & Topcon TRC-NW6 & Lesion detection \\\hline

\href{http://www.aldiri.info/REVIEWDB/REVIEWDB.aspx}{REVIEW}~\cite{DB_REVIEW}                       & 2008 & \makecell{$1024\times1360$ - \\ $2438\times3584$}                  & 16 &$\approx45^{\circ}$ & NA & NA  &NA  &\makecell{Canon
60 UV, \\JVC 3CCD,\\Zeiss FF 450} & CRBV width estimation \\\hline

\href{http://webeye.ophth.uiowa.edu/ROC/}{ROC}~\cite{DB_ROC_Q1}                          & 2010 &  \makecell{$1392\times1394$ -\\ $576\times768$ } & 100 &\makecell[r]{$\approx30^{\circ}$\\$-45^{\circ}$}& NA & NA  &NA  &\makecell{Topcon NW 100 \\Topcon NW 200 \\ Canon CR5-45NM}& MA detection \\\hline

\href{http://www.varpa.es/research/ophtalmology.html\#vicavr}{VICAVR}~\cite{DB_VICAVR-2_Q2}                       & 2010 &  $584\times768$  & 58 &$45^{\circ}$& 96 & 30 - 80  &NA  &\makecell{Topcon NW-100}& A/V ratio estimation\\\hline

\href{https://medicine.uiowa.edu/eye/inspire-datasets}{INSPIRE-AVR}~\cite{DB_INSPIRE-AVR_Q1}  & 2011 & $2048\times2392$  & 40       &$30^{\circ}$ & NA & NA  &NA  &Zeiss fundus camera & A/V ratio estimation\\\hline

\href{https://staffnet.kingston.ac.uk/~ku15565/CHASE_DB1/assets/CHASEDB1.zip}{CHASE\_DB1}~\cite{DB_CHASE_Q1,DB_CHASEDB1_Q2}     & 2012 & $960\times999$    & 28 & $30^{\circ}$ & 14 & 9-10  &NA  & Nidek NM-200-D & CRBV analysis\\\hline

\href{http://www.adcis.net/en/third-party/e-ophtha/}{E-ophtha}\cite{DB_E-OPHTHA_Q4}                      & 2013 & $1696\times2544$  & 463      &$\approx45^{\circ}$& NA & NA  &NA  & NA & DR detection \\\hline

\href{https://www5.cs.fau.de/research/data/fundus-images/}{HRF\_DR}~\cite{DB_HRF_DR_Q2}        & 2013 & $ 2336 \times 350$  & 45       &$45^{\circ}$& 45 & NA  &NA  & Canon CR-1& CRBV segmentation \\\hline

\href{https://www5.cs.fau.de/research/data/fundus-images/}{HRF\_RIQA}~\cite{DB_HRF_RIQA}    & 2013 & $2592\times3888$  & 26       &$45^{\circ}$& 18 & NA  &NA  & Canon CR-1 & Quality assessment \\
                             & & $3456\times5184$  & 10       &&& &NA  && \\\hline

\href{http://www.adcis.net/en/third-party/messidor2/}{Messidor-2}~\cite{DB_MESSIDOR2_Q1}                   & 2013 & \makecell{$1440\times960$\\$2240\times1488$\\$2304\times1536$} & 1748         &$45^{\circ}$ & NA & NA  &NA  & Topcon TRC NW6  & DR detection \\\hline

\href{https://figshare.com/articles/Advancing_Bag_of_Visual_Words_Representations_for_Lesion_Classification_in_Retinal_Images/953671/2}{DR1}~\cite{DB_DR1DR2_Q1}           & 2014 & $480\times640$    & 1077     & NA & NA & NA  &NA  & Topcon TRC-50X & RIQA \\\hline

\href{https://figshare.com/articles/Advancing_Bag_of_Visual_Words_Representations_for_Lesion_Classification_in_Retinal_Images/953671/2}{DR2}~\cite{DB_DR1DR2_Q1}           & 2014 & $575\times867$    & 520      & NA & NA & NA  &NA  & Topcon TRC-NW8 & RIQA \\\hline

\href{https://www.kaggle.com/c/diabetic-retinopathy-detection/data}{Kaggle}~\cite{DB_KAGGLE_Q3}         & 2015 & \makecell{various} & 88702 & NA & 44351 & NA  &NA  & NA & DR detection\\\hline

\href{https://projects.ics.forth.gr/cvrl/fire/}{FIRE}~\cite{DB_FIRE}             & 2017 & $2912\times2912$  & 268      &$45^{\circ}$& 39 & 19-67  &NA  & Nidek AFC-210 & Retina registration \\\hline

\href{https://auckland.figshare.com/articles/UoA-DR_Database_Info/5985208/5}{UoA-DR}~\cite{DB_UoA-DR}          & 2017 & $2056\times2124$  & 200      &$45^{\circ}$ & NA & NA  &NA  &Zeiss VISUCAM 500& DR detection \\\hline

\href{https://deepblue.lib.umich.edu/data/concern/data_sets/3b591905z?locale=en}{BinRushed}~\cite{DB_Magrabia} & 2018 & $1584\times2376$ & 195 & NA & NA & NA  &NA  & Canon CR1 & Glaucoma analysis \\\hline

\href{https://idrid.grand-challenge.org/}{IDRiD}~\cite{DB_IDRID} & 2018 & $2848\times4288$ & 516 & $50^{\circ}$ & NA & NA &NA  & Kowa VX-10$\alpha$ & DR/DME grading, OD/lesion seg. \\\hline

\href{https://figshare.com/articles/dataset/LES-AV_dataset/11857698}{LES-AV}~\cite{LESAV} & 2018 & $1620\times1444$ & 22 & NA & NA & 53-90 &NA& NA &  \makecell{Artery/vein classification, \\ CRBV segmentation} \\\hline

\href{https://deepblue.lib.umich.edu/data/concern/data_sets/3b591905z?locale=en}{Magrabia}~\cite{DB_Magrabia} & 2018 & $1936\times2743$ & 95 & NA & NA & NA  &NA  & Topcon TRC 50DX & Glaucoma analysis \\\hline

\href{https://www.kaggle.com/c/aptos2019-blindness-detection}{APTOS 2019}~\cite{aptos2019} & 2019 & \makecell{$1734\times1734$ - \\ $5184\times3456$} & 3662 & NA & NA & NA & NA  & NA & DR grading \\\hline

\href{https://github.com/nkicsl/DDR-dataset}{DDR}~\cite{LI2019} & 2019 & \makecell{$702\times706$ - \\$5184\times3456$} & 13673 & 45$^{\circ}$ & 9598 & 1-100 &NA& NA & DR grading + lesion segmentation \\\hline

\href{https://palm.grand-challenge.org/}{PALM}~\cite{DB_PALM}                         & 2019 &     \makecell{$1444\times1444$ \\ $2056\times2124$}              &    1200      &$45^{\circ}$&720& \makecell[r]{37.5\\(Avg.)} &NA  & Zeiss Visucam 500 & \makecell{Myopia detection\\ Lesions segmentation} \\\hline

\href{https://figshare.com/articles/dataset/PAPILA/14798004}{PAPILA}~\cite{Kovalyk2022_PAPILA} & 2022 & $1934\times2576$ & 488 & 30$^{\circ}$ & 244 & 15-90 &NA& Topcon TRC-NW400 & Glaucoma assessment \\\hline

\href{https://physionet.org/content/brazilian-ophthalmological/1.0.0/}{BRSET}~\cite{Nakayama2024_BRSET} & 2024 & \makecell{$874\times951$ - \\ $2,304\times2,984$} & 16266 & 45$^{\circ}$ & 8524 & \makecell[r]{57.6\\(Avg.)} &NA& Nikon NF505 \& Canon CR2 & Multi-label disease classification \\\hline

\makecell[l]{\href{https://data.mendeley.com/datasets/s9bfhswzjb/1}{Eye Disease}\\\href{https://data.mendeley.com/datasets/s9bfhswzjb/1}{Image Dataset}~\cite{Sharmin2024_EDID}} & 2024 & \makecell{$2004\times1690$} & 5335 & NA & NA & NA &NA& \makecell{Topcon TRC-50DX (+Nikon D7500)\\Topcon TL-211 (+Nikon D90)} & \makecell{Nine eye disease classification} \\\hline

\href{https://data.mendeley.com/datasets/959whsbc6v/1}{BMRD}~\cite{BMRD_db} & 2025 & $2590\times1794$ & 1786 & NA & NA & NA & NA & NA & \makecell{DR, AMD \& Glaucoma\\severity grading} \\\hline

\href{https://figshare.com/articles/dataset/_b_FD3611_b_A_Multi-Class_Color_Fundus_Image_Dataset_for_Retinal_Disease_Classification/32086296?file=64010341}{FD3611}~\cite{FD3611_db} & 2026 & \makecell{$676 \times 698$\\- $3509 \times 2338$} & 3611 & NA & 2270 & 3-89 & NA & NA & Four retinal disease classification \\\hline

\makecell[l]{\href{https://data.mendeley.com/datasets/z227d626vm/1}{Rajbari Eye}\\\href{https://data.mendeley.com/datasets/z227d626vm/1}{Clinic Dataset}~\cite{rajbari_db}} & 2026 & $2500\times1794$ & \makecell[r]{1222\\(original)} & NA & NA & NA &NA& NA & 11-class ocular disease classification \\\hline

\hline

\textbf{MCFI (Ours)} & \textbf{--} &
$\mathbf{3072\times3072}$ &
\textbf{442} &
$\mathbf{45^{\circ}}$ &
\textbf{37} &
\textbf{10--69}  &\textbf{Yes}&
\textbf{Crystalvue NFC-700} &
\makecell{\textbf{Multi-session retinal analysis}\\
\textbf{and biometric research}}
\\\hline

\end{tabular} 
}
\end{table}

Several publicly available fundus image datasets, summarized in Table~\ref{tab:dataset}, have facilitated progress in fundus image analysis and computer-aided diagnosis across specific biomedical applications, including diabetic retinopathy detection \cite{Khan2021}, glaucoma assessment~\cite{DB_IDRID}, and retinal vessel segmentation~\cite{Kovalyk2022_PAPILA}~\cite{DB_DRIVE_Q1}. Although they provide valuable resources for algorithm development and benchmarking, many existing datasets have limitations in terms of demographic metadata, bilateral image availability, and repeated observations across different imaging sessions. In particular, datasets containing images from the same participants across multiple acquisition sessions remain relatively limited. The lack of longitudinal observations restricts the systematic investigation of temporal variations in retinal appearance, cross-session image registration, and the stability of retinal features. Similarly, the inconsistent availability of images from both eyes limits bilateral retinal analysis and the evaluation of biometric methods under different eye-side conditions.

\begin{figure}[!h]
    \centering
    \includegraphics[width=\textwidth]{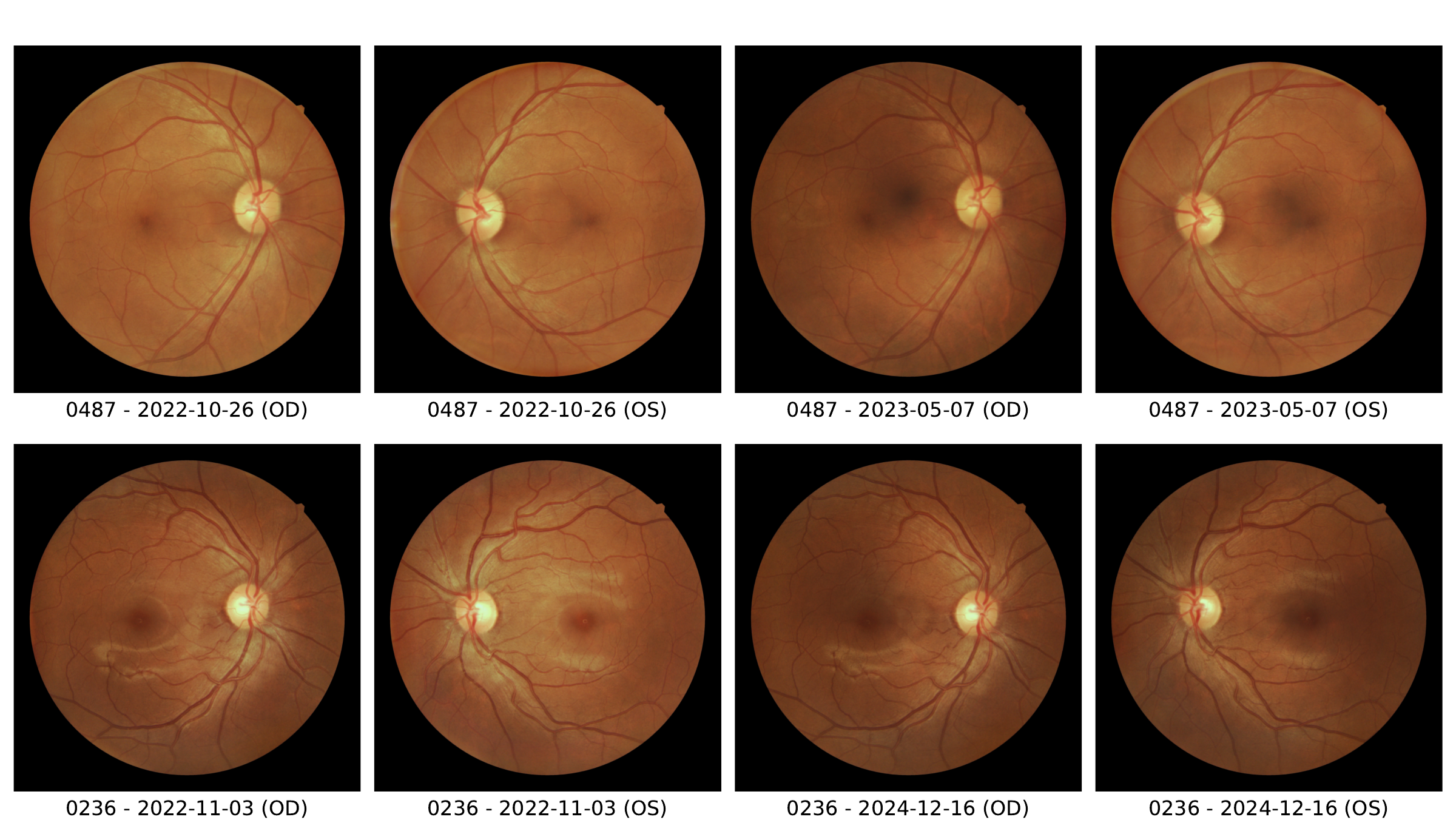}
    \caption{Representative fundus images from the dataset, illustrating variation across gender, imaging session, and eye. The images in the first row are from a male participant, while those in the second row are from a female participant. The first and second columns show the right eye (OD) and left eye (OS), respectively, captured during the first imaging session, while the third and fourth columns show the corresponding right eye (OD) and left eye (OS) captured during the last imaging session of each participant. Participant IDs, session dates, and eye labels are indicated above each image.}
    \label{fig:image_plot}
\end{figure}

To address these limitations, we developed the Multi-session Colored Fundus Image (MCFI) dataset, combining bilateral fundus images acquired from the same participants across multiple imaging sessions (Fig.~\ref{fig:image_plot}) with supplementary demographic and health-related metadata. The metadata include age, gender, ocular conditions, treatment history, symptoms, and selected systemic health factors, all of which are self-reported and have not been independently clinically verified. This combination provides a resource for biomedical image analysis and retinal biometrics, supporting investigations of temporal retinal variations, bilateral characteristics, and the robustness of image-processing methods across imaging sessions and eye laterality.

\section{Dataset Description}

The MCFI dataset comprises color fundus images collected from 37 participants at the Department of Computer Science and Engineering, Faculty of Engineering, University of Rajshahi, Rajshahi, Bangladesh, between September 2022 and April 2026. It was designed as a multi-session, bilateral fundus image resource, incorporating repeated observations of both eyes across different acquisition dates. The number of images acquired per eye varied across sessions, with some sessions containing multiple images of the same eye. A summary of the dataset is provided in Table~\ref{tab:dataset-summary}.

\begin{table}[!h]
\centering
\caption{Summary of the MCFI dataset.}
\label{tab:dataset-summary}
\begin{tabular}{lr}
\toprule
\textbf{Description} & \textbf{Value} \\
\midrule
Number of participants & 37 \\
Number of imaging sessions & 84 \\
Total number of fundus images & 442 \\
Right-eye (OD) images & 214 \\
Left-eye (OS) images & 228 \\
Male participants & 32 \\
Female participants & 5 \\
Age range & 10-69 years \\
Image format & JPEG \\
\bottomrule
\end{tabular}
\end{table}

\begin{figure}
    \centering
    \includegraphics[width=\textwidth]{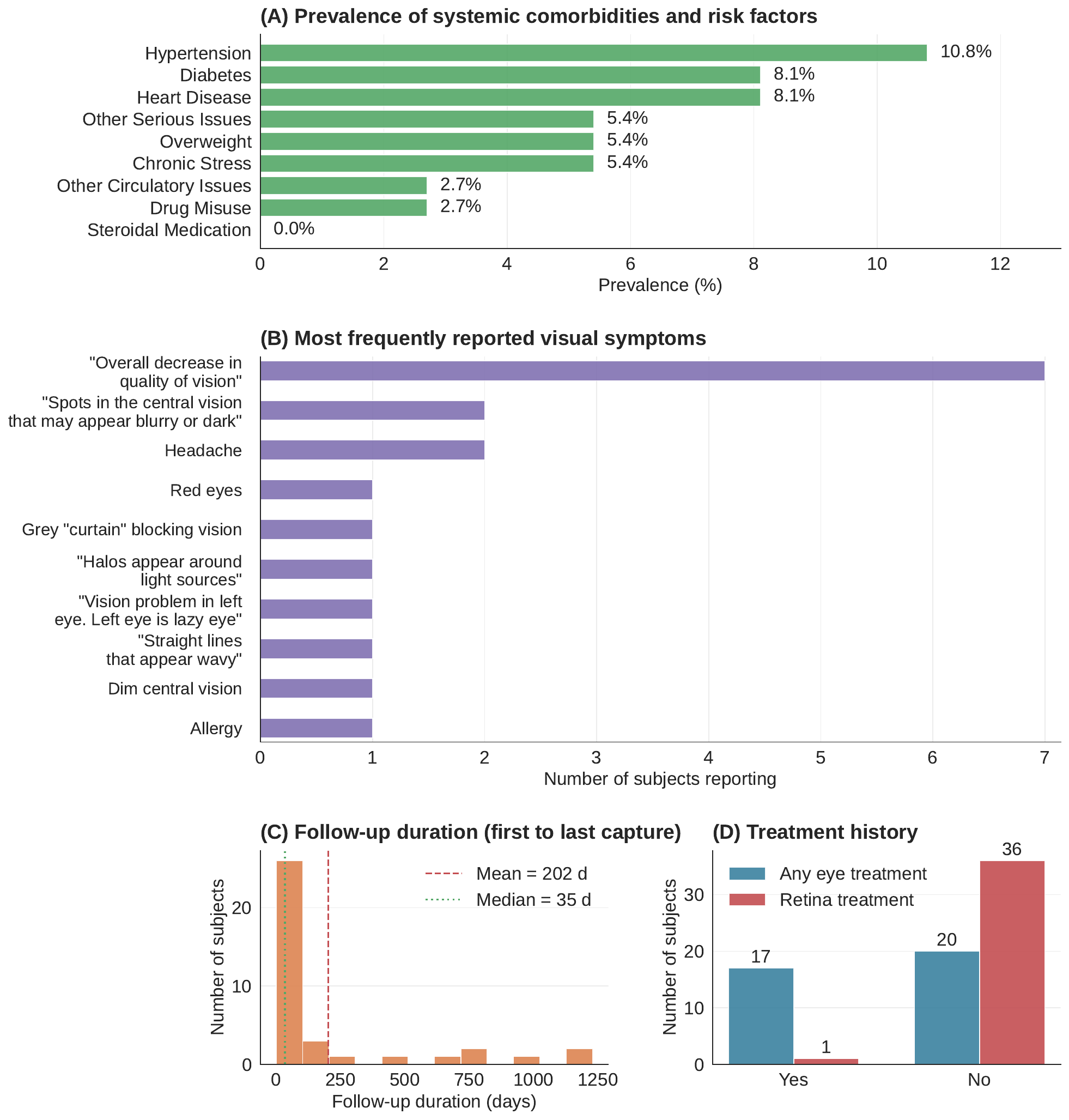}
    \caption{Self-reported health metadata and participant health profile. (A) Prevalence (\%) of systemic comorbidities and medical risk factors reported across the participants. (B) Frequency of the top reported visual symptoms among participants. (C) Distribution of follow-up durations in days between first and last imaging sessions, with dashed lines indicating mean and median values.  (D) Distribution of prior general eye treatments and retinal interventions (Yes vs. No).}
    \label{fig:clinic_stat}
\end{figure}

Fundus images were captured using an NFC-700 Automatic Non-Mydriatic Retinal Camera equipped with a 12-megapixel image sensor and a field of view of $45^\circ$. The dataset comprises 84 imaging sessions and 442 RGB fundus images, including 214 right-eye (oculus dexter, OD) images and 228 left-eye (oculus sinister, OS) images. Each participant contributed images across 2--7 imaging sessions, with the number of images per participant ranging from 3 to 26. The mean and median intervals between consecutive imaging sessions were 202 and 35 days, respectively (Figure~\ref{fig:clinic_stat}).

\begin{figure}
    \centering
    \includegraphics[width=\textwidth]{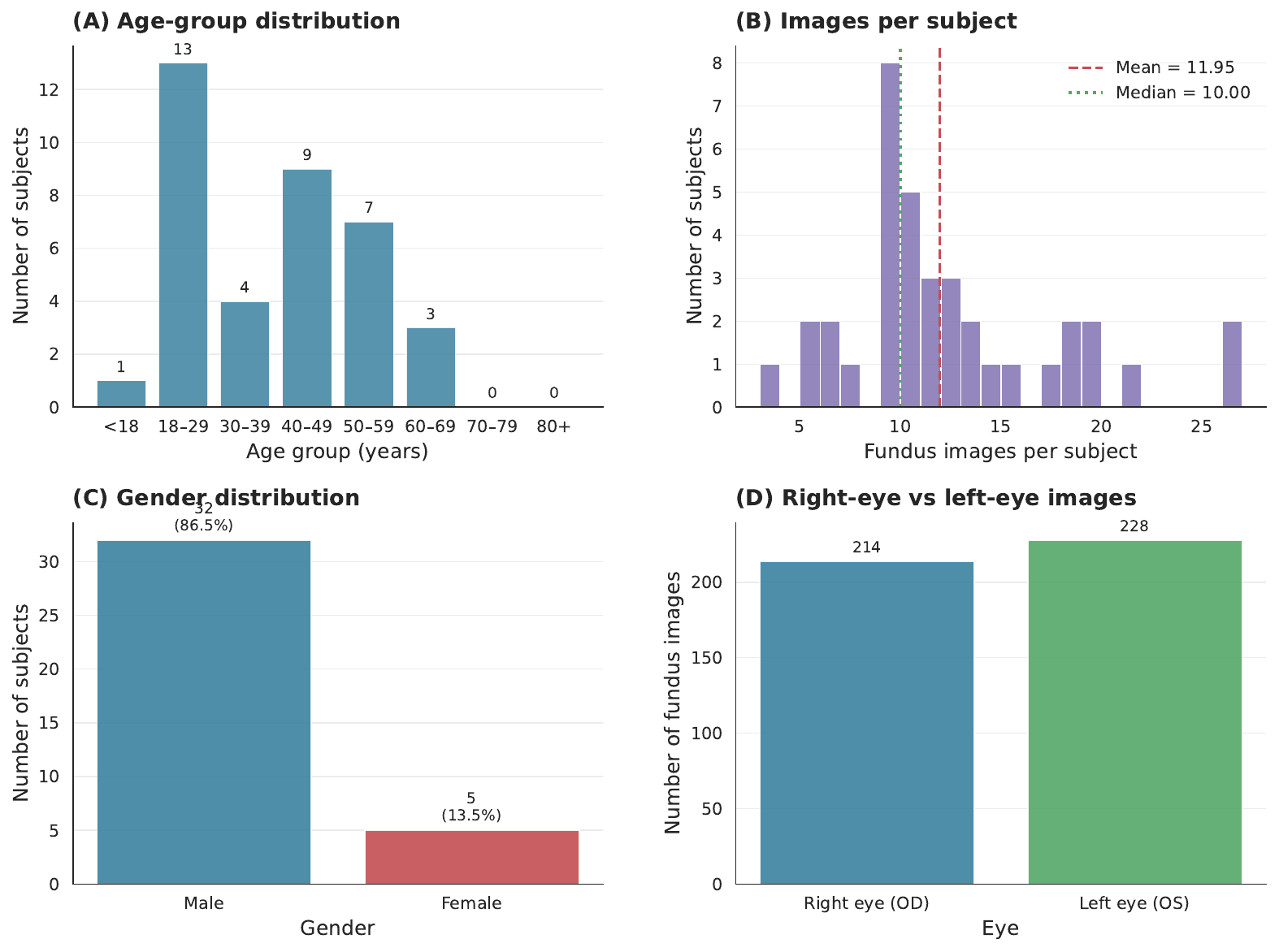}
    \caption{Demographic and imaging characteristics of the study cohort. (A) Distribution of participants across age groups at the time of first image capture. (B) Distribution of the number of fundus images acquired per participant, with mean and median indicated by dashed and dotted vertical lines, respectively. (C) Gender distribution of the study participants, shown as counts and percentages. (D) Distribution of fundus images by eye, showing right-eye (OD) and left-eye (OS) images.}
    \label{fig:db_stat}
\end{figure}

\section{Dataset Organization}

The dataset is organized hierarchically according to participant identifier, acquisition date, and eye side using standardized directory structures and file-naming conventions. Each participant has a unique directory identified by a four-digit participant identifier. Within each participant directory, separate directories are provided for individual imaging dates, each containing a \texttt{Retina} subdirectory with the corresponding fundus images. A simplified representation of the directory structure is shown below.
\begin{verbatim}
MCFI_Dataset/
|-- images/
|   |-- 0001/
|   |   |-- 20220918/
|   |   |   `-- Retina/
|   |   |       |-- 0001_Retina_OD_20220918_175231.jpg
|   |   |       |-- 0001_Retina_OS_20220918_175011.jpg
|   |   |       `-- ...
|   |   `-- 20221101/
|   |       `-- Retina/
|   |           |-- 0001_Retina_OD_20221101_113004.jpg
|   |           `-- ...
|   |-- ...
|   |   |-- ...
|   |   |   `-- Retina/
|   |   |       |-- ...
|   |   |       `-- ...
|   |   `-- ...
|   `-- ...
`-- metadata.csv
\end{verbatim}
Each fundus image follows the naming convention: \begin{verbatim} [ParticipantID]Retina[Eye][Date][Time].jpg \end{verbatim}
For example, \texttt{0001\_Retina\_OD\_20220918\_175231.jpg} identifies an image belonging to participant \texttt{0001}, acquired from the right eye (\texttt{OD}) on 18 September 2022 at 17:52:31. The identifier \texttt{OS} denotes the left eye. The fundus images are stored in JPEG format, with a resolution of $3072\times3072$ pixels and RGB color representation. The mean file size is 1.33 MB.

In addition to the fundus images, a CSV file named \texttt{metadata.csv} is provided alongside the image directories. It contains participant-level metadata, primarily including age and gender. Where available, it also includes information on ocular conditions and symptoms, eye and retinal treatment history, and the frequency of ophthalmologist visits. Additional health-related information covers diabetes, heart disease, chronic stress, hypertension, medication use, overweight status, drug misuse, and other circulatory or serious health conditions. All fields recorded in \texttt{metadata.csv} are described in Table~\ref{tab:metadata-fields}. The demographic and imaging characteristics of the MCFI dataset, including participant age, gender, image counts, and eye-side distribution, are illustrated in Figure~\ref{fig:db_stat}. Distributions of selected health-related factors, follow-up durations, reported visual symptoms, and previous ocular treatments are illustrated in Figure~\ref{fig:clinic_stat}.

\begin{table}[!htb]
\centering
\caption{Description of metadata fields collected in the multi-session retinal imaging dataset.}
\label{tab:metadata-fields}
\resizebox{\textwidth}{!}{
\begin{tabular}{ll}
\hline
\textbf{Field} & \textbf{Description} \\
\hline
ID & Unique participant identifier \\
Date of Birth (YYYY-MM-DD)& Participant's date of birth in YYYY-MM-DD format\\
Gender & Gender of the participant (Male/Female)\\
Date of First Session & Date of the participant's first image capture \\
Age at First Session& Participant's age (years) at the time of first image capture \\
Date of Last Session& Date of the participant's most recent image capture \\
Number of Sessions& Number of distinct imaging sessions recorded for the participant \\
Total Images& Total number of fundus images captured across all sessions \\
Number of OD Images& Number of images captured of the right eye (oculus dexter) \\
Number of OS Images& Number of images captured of the left eye (oculus sinister) \\
Experience of Any Kind of Eye Treatments& Whether the participant has ever undergone any eye treatment (Yes/No) \\
Any Symptoms of Eye Problems & List of visual symptoms experienced (e.g., blurred vision, floaters, halos) \\
Eye Treatments Description & Description of the eye treatment received \\

Diabetes (years) & Duration of diabetes diagnosis, in years (blank if absent) \\
Heart Disease (years) & Duration of heart disease diagnosis, in years (blank if absent) \\
Chronic Stress (years) & Duration of chronic stress condition, in years (blank if absent) \\
Hypertension (years) & Duration of hypertension diagnosis, in years (blank if absent) \\
Steroidal Medication (years) & Duration of steroidal medication use, in years (blank if absent) \\
Drug Misuse (years) & Duration of drug misuse history, in years (blank if absent) \\
Other Circulatory Issues (years) & Duration or description of other circulatory conditions (blank if absent) \\
Overweight & Whether the participant is overweight (Yes/blank) \\
Other Serious Issues & Description of other serious health conditions (e.g., asthma) \\

Note from Camera Operator & Notes on ocular findings recorded by the camera operator \\
Experience of Retina Treatment & Whether the participant has undergone retina-specific treatment (Yes/No) \\
Description of Retina Treatment & Description of the retina treatment received \\
Ophthalmologist Visit & Description of the number of ophthalmologist visits \\
\hline
\end{tabular}}
\end{table}

\section{Limitations}

The MCFI dataset has several limitations that should be considered when using it for research. First, it includes a relatively small number of participants (37), which may limit the generalizability of findings to larger and more diverse populations. Second, the number of imaging sessions per participant is limited, ranging from 2 to 7. Furthermore, some consecutive sessions occurred at relatively short intervals (as little as 1 day), which may be insufficient to capture substantial temporal changes in retinal features. Third, images were acquired by a non-medical operator who had received a relatively short period of training in operating the NFC fundus camera. Consequently, variations in image quality and potential operator-related effects may be present. Image acquisition was also performed in an office-room environment where ambient lighting was not consistently controlled or maintained in complete darkness, as is commonly preferred in professional ophthalmic imaging settings. Such variations in illumination may have introduced additional variability in image quality. Finally, clinical and health-related metadata are not available for all participants, and the extent of missing information varies across individuals. Furthermore, the available demographic, health, and treatment information, including participant age, was self-reported and was not independently verified through official records, clinical examinations, diagnostic tests, or medical documentation. Therefore, these attributes should be interpreted as participant-reported information rather than clinically confirmed data, and their potential missingness and reliability should be considered in subsequent analyses.

\section{Ethics Statement}
Ethical approval for this study was obtained prior to data collection from the Institutional Animal, Medical, Ethics, Bio-Safety and Bio-Security Committee (IAMEBBC), Institute of Biological Sciences (IBSc), University of Rajshahi, Bangladesh (Approval No. 249(35)/320/IAMEBBC/IBSc). Participants were recruited through personal communication, letters distributed to university offices, social media advertisements, and posters displayed across the university campus. Participation was entirely voluntary. Before data collection, all participants were informed about the study objectives, data collection procedures, and intended use of their fundus images and associated metadata. Written informed consent was obtained from each participant before imaging. For participants below 18 years of age, written informed consent was obtained from their legal guardians. Participants were informed that the collected data would be used and shared solely for research purposes, including the development of non-medical diagnostic methods, and that the dataset was not intended for providing individual clinical diagnoses. Participants were primarily interested in receiving preliminary, non-diagnostic information about the possible presence of retinal abnormalities or other retina-related health concerns. They were free to decline participation or withdraw from the study at any stage, including after image acquisition, without any penalty or adverse consequences. To protect participant privacy and confidentiality, the collected images and associated data were anonymized, and personally identifiable information was not included in the dataset. The identifiable information were handled and stored securely and is not publicly available. Appropriate measures were implemented throughout the data collection, processing, and storage stages to safeguard the privacy and confidentiality of the participants.

\section*{Acknowledgements}
This research was supported by the Faculty of Engineering, University of Rajshahi, under grant numbers A-71/5/52/r.u./engg.-8/2020-2021 and A-390/5/52/r.u./engg.-8/2021-2022, and by the Rajshahi University Research Fund under grant number A-592/r.u./2022-2023(5-12-2022). The authors gratefully acknowledge Prof. Dr. Golam Sabbir Sattar, Department of Geology and Mining, University of Rajshahi, for facilitating the Rajshahi University Research Fund that supported this research.

\section*{Data Availability}
The MCFI dataset is publicly available through the Mendeley Data repository and can be accessed via the following DOI: \url{https://doi.org/10.17632/stskv6zjt9.1}.

\nolinenumbers

\bibliography{library}

\bibliographystyle{abbrv}

\end{document}